\documentclass[letterpaper, 10 pt, conference]{ieeeconf}  

\IEEEoverridecommandlockouts                              

\usepackage{url}
\usepackage[T1]{fontenc} 
\usepackage{xcolor}
\newcommand{\skillrevision}[1]{#1}
\usepackage{graphicx}
\usepackage{amsmath}
\usepackage{subcaption}
\usepackage{adjustbox}
\usepackage{amsmath,amssymb}
\usepackage{algorithm}
\usepackage{algpseudocode}
\usepackage{stfloats}
\usepackage{graphicx}
\usepackage{cuted}
\usepackage{capt-of}
\usepackage[hidelinks]{hyperref}

\title{\LARGE \bf
Balanced Population Evolution for Coordinated Teamplay \\in Multi-Agent Robot Soccer
}

\author{Jiayi~Zhao$^{1,2,3,4}$, Haitong~He$^{1,3}$, Kangyu~Huang$^{1,3}$, Pucheng~Shao$^{2}$, WenZheng~Peng$^{2}$\\
Jianfeng~Liao$^{2}$, Zhongyu~Li$^{1,3}$, Zike~Yan$^{1,3}$%
\thanks{$^{1}$Hong Kong Embodied AI Lab.}%
\thanks{$^{2}$QYRO.}%
\thanks{$^{3}$The Chinese University of Hong Kong.}%
\thanks{$^{4}$School of Artificial Intelligence, Beihang University, Beijing, China.}}%

\begin{document}

\IEEEaftertitletext{\vspace{-3.5\baselineskip}}
\maketitle
\thispagestyle{empty}
\pagestyle{empty}

\begin{strip}
    \centering
    \includegraphics[width=0.98\linewidth]{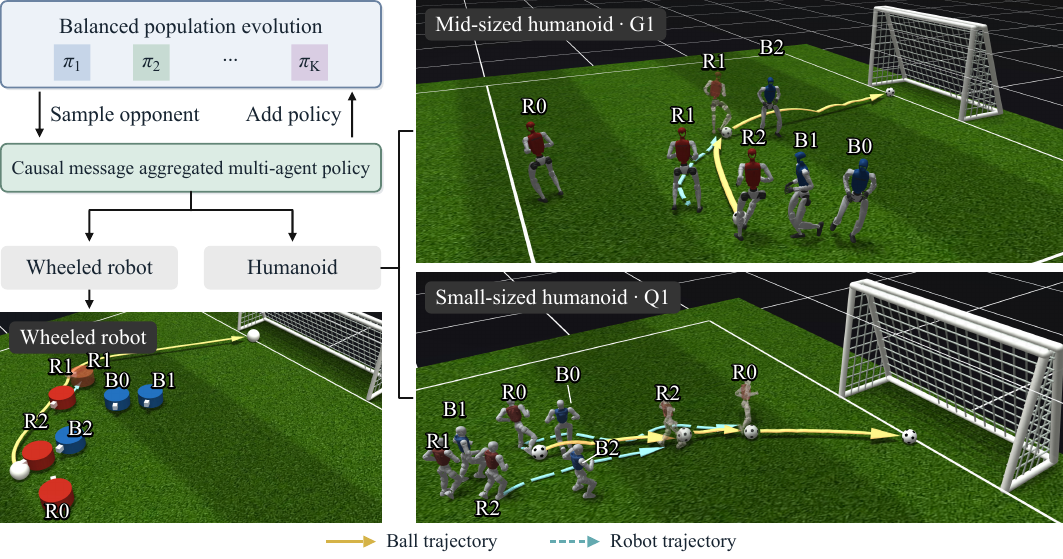}
    \captionof{figure}{
    Overview of our framework for multi-agent robot soccer on wheeled robots and two types of humanoids. The trained multi-agent policy selects atomic skills on humanoids and directly controls wheeled robots. We obtain the policy through balanced population evolution, and teammate messages are causally aggregated to support teamplay.
    }
    \label{fig:overview}
\end{strip}

\begin{abstract}
Multi-agent robot soccer is a challenging mixed cooperative-competitive game, combining long-horizon decision making, complex physical interactions, and complex coordination strategies. Such a setting exhibits substantial non-transitivity, making population-based training a promising approach for effective multi-agent reinforcement learning (MARL). Fictitious Cross-Play (FXP) combines continuous policy learning with counter-policy training to overcome suboptimal team strategies in methods based on self-play (SP) while alleviating the high cost of iteratively training best responses (BRs). However, in robot soccer, with its high-dimensional control and large joint action spaces, we observe that FXP can stagnate in overly conservative play, while growing populations incur increasing evaluation costs. We propose FXP*, a variant of FXP with balanced population evolution that combines empirical dominance pruning with an additive sampling floor to maintain exposure to moderately challenging opponents that can provide useful training signals while reducing payoff evaluation costs. We further introduce causal message aggregation (CMA) to leverage teammate information for better team performance. The framework is instantiated with a hierarchical policy that combines high-level teamplay with pretrained low-level skills. We evaluate the proposed method in wheeled robot soccer, where it outperforms all compared methods in direct competition, with ablation studies supporting the contribution of each component. We further demonstrate teamplay with mid-sized and small-sized humanoids up to 3v3 matches, where the learned policies exhibit emergent coordination behaviours including passing, division of labour, and tactical off-ball movement. More complex teamplay behaviours are showcased on our \href{https://aplumcat.github.io/balanced-population-evolution-website/}{\textcolor{blue}{project page}}.
\end{abstract}
\section{INTRODUCTION}


Robot soccer provides a representative and particularly challenging testbed for studying multi-agent coordination. Soccer can be viewed as a game of skills, where agents experience continuous progress and have access to diverse game styles through different skills and strategies. In such games, non-transitive policy cycles emerge, where policies can defeat one another without any single policy achieving absolute dominance. {
Prior work has shown that the size of the action space, the number of players, and the time horizon required to determine the outcome of an interaction all contribute to the dimensionality of non-transitive cycles~\cite{czarnecki2020realgame}. In robot soccer, the combination of diverse skills, complex physical interactions, and long-horizon decision making produces a highly non-transitive strategy space, where no single strategy within a cycle can consistently dominate diverse opponent tactics.
} This makes achieving effective and sustained policy improvement particularly challenging when training against a single opponent or through conventional SP.

Thus, population-based training provides a promising approach for learning robust strategies. FXP~\cite{xu2023fxp} combines continuous SP-based learning with BR-based counter-policy training to overcome suboptimal team strategies while maintaining training efficiency. By introducing counter policies that actively exploit the weaknesses of the main policy, FXP aims to escape local equilibria. However, in multi-agent robot soccer, given the large strategy space induced by diverse skills, dynamic interactions, and long-horizon coordination, policy improvement can stall under a limited training budget. In practice, we observed overly conservative play in our wheeled robot experiments. This may reflect an imbalance in the learning opportunities provided by the opponent distribution, favoring loss avoidance over the development of effective attacks. On the other hand, retaining weak opponents in the population may waste valuable training resources while providing little useful learning signal. These challenges highlight the importance of efficient population management and balanced opponent sampling.

Motivated by these challenges, we first introduce $\mathrm{FXP}^{*}$, a modified FXP framework that combines iterated elimination of strictly dominated strategies (IESDS) in the empirical game with an additive sampling floor to balance opponent sampling and reduce payoff evaluation costs. By maintaining exposure to moderately challenging opponents, we aim to preserve informative learning signals for policy updates and support effective and efficient learning under a limited training budget. In addition, we introduce CMA into the MARL policy to facilitate coordination through asymmetric aggregation of latent messages among agents ordered by their distance to the ball. Such MARL policy is trained with pretrained low-level skills in a hierarchical framework, where it selects skills and specifies their execution commands. This reduces the exploration burden on high-level decision-making and enables the teamplay framework to be applied to highly dynamic embodiments such as humanoid robots. We evaluate our approach in both wheeled and humanoid robot soccer settings, demonstrating superior competitive performance in the wheeled robot setting and emergent coordination behaviours, including passing and tactical off-ball movement, in humanoid soccer.

Our key contributions are summarized as follows: (1) We introduce $\mathrm{FXP}^{*}$, a population-based multi-agent learning algorithm with balanced population evolution for more effective and efficient policy training under a limited training budget; (2) We develop a hierarchical framework for multi-agent robot soccer, incorporating CMA for better team performance and integrating high-level teamplay with pretrained low-level skills to enable its extension to high-dimensional humanoid robots; (3) We conduct extensive evaluations in wheeled and humanoid robot soccer, demonstrating the effectiveness of the proposed approach through emergent coordination behaviours and higher win rates against the compared baselines.

\section{Related Work}
\subsection{Robot Soccer}

Existing embodied soccer research has explored both soccer-specific motor skills and multi-agent teamplay. At the low level, recent work has developed specialized motor skills for different soccer tasks. For \textbf{dribbling}, locomotion pretraining and curriculum learning~\cite{wang2026dribble} enable precise ball manipulation while maintaining dynamic balance. For \textbf{kicking}, reference motion tracking, teacher--student training, and perception--action integration~\cite{kong2026kick,xu2026striker,wang2026reactive} have been employed to achieve dynamic foot--ball interactions and directional kicking. For \textbf{goalkeeping}, position-conditioned motion priors~\cite{ren2026goalkeeper} enable agile interception of fast-moving balls. SkillX~\cite{ye2026skillx} further integrates multiple soccer skills into a unified command-conditioned policy, enabling smooth skill transitions. While these studies provide important building blocks for humanoid soccer, autonomous skill selection and coordination among multiple robots in competitive games remain separate challenges.

At the high level, approaches to multi-agent soccer have evolved from rule- and heuristic-based frameworks~\cite{akiyama2013helios,nadiri2025swarm,hasselbring2026bhuman} to learning-based methods~\cite{smit2023scaling}. MARLadona~\cite{li2025marladona} introduced a MARL framework based on an improved global entity encoder (GEE) with permutation-invariant max pooling and SP, enabling scalable teamplay with wheeled robots in matches of up to 11 vs. 11. Su et al.~\cite{su2025toward} further combined pretrained locomotion and ball-manipulation skills with high-level Multi-Agent Proximal Policy Optimization (MAPPO)~\cite{yu2022surprising} and FSP~\cite{heinrich2015fsp}, demonstrating coordination behaviours on quadrupedal robots. In parallel, multi-agent strategic coordination has been extensively studied in {Google Research Football}~\cite{kurach2020grf,lin2023tizero,huang2021tikick}, {where agents select game-inspired actions}. Nevertheless, extending learned teamplay to humanoid robots with many degrees of freedom and complex whole-body dynamics remains non-trivial. Liu et al.~\cite{liu2022motor} demonstrated integrated motor control and teamplay with physically simulated humanoid avatars in 2 vs. 2 soccer, with teamplay training requiring approximately six weeks using 4,096 actors running on central processing units (CPUs) and a learner running on a 16-core second-generation tensor processing unit.

\subsection{MARL Frameworks}

For policy optimization, MAPPO~\cite{yu2022surprising} is a widely used MARL algorithm following the centralized training with decentralized execution paradigm. In cooperative multi-agent tasks, the effectiveness of an agent's action depends on the actions of its teammates. Message aggregation provides a natural mechanism for modeling such interdependencies and facilitating team coordination. The communication neural net (CommNet)~\cite{sukhbaatar2016learning} aggregates teammates' hidden states into a shared latent representation through symmetric communication, whereas the bidirectionally coordinated net (BiCNet)~\cite{peng2017multiagent} introduces asymmetric communication through bidirectional recurrence over a fixed agent ordering. Such an ordering can provide a coordination convention for resolving ambiguities among multiple optimal joint actions, where individually reasonable actions may form a suboptimal joint action~\cite{busoniu2008surveyofmarl}.

At the level of inter-team competition, conventional SP can get trapped in non-transitive policy cycles~\cite{czarnecki2020realgame}, motivating population-based training against a mixture of historical strategies as in FSP~\cite{heinrich2015fsp}. However, even with historical opponents, SP-based methods can still converge to exploitable suboptimal joint policies in mixed cooperative--competitive games~\cite{xu2023fxp}. AlphaStar~\cite{vinyals2019grandmaster} extends FSP through prioritized opponent sampling and league training with dedicated exploiters, starting from policies pretrained on human data. Policy-Space Response Oracles (PSRO)~\cite{lanctot2017unified} construct a population by iteratively training approximate BRs to fixed opponent mixtures determined by a meta-solver, but repeatedly training new joint policies can be computationally expensive. FXP~\cite{xu2023fxp} combines continuous SP-based learning with counter-policy training to address the limitations of SP-based and iterative BR methods. The main policy trains against itself, historical main policies, and counter policies, while the counter policies learn BRs to a mixture of historical main policies. However, in our wheeled robot experiments, standard FXP produced policies with persistently high draw rates. Motivated by this observation and the increasing cost of population evaluation, we introduce $\mathrm{FXP}^{*}$ with balanced population evolution to support effective and efficient policy training. We further introduce CMA for enhanced team coordination and integrate the learned teamplay with low-level atomic skills supporting smooth skill transitions for application to humanoid soccer.

\section{Preliminaries}
\subsection{Markov Games}
\label{sec:POMG}

The overall MARL problem is commonly modeled as a Markov game (MG)~\cite{littman1994markov}, which generalizes the Markov decision process to multiple interacting agents.

An MG is defined by the tuple
$\mathcal{G}=\langle\mathcal{N},\mathcal{S},\mathcal{A},\mathcal{P},\mathcal{R},\gamma\rangle$,
where $\mathcal{N}=\{1,\ldots,N\}$ denotes the set of agents,
$\mathcal{S}$ is the global state space,
$\mathcal{A}=\mathcal{A}_1\times\cdots\times\mathcal{A}_N$ is the joint action space,
$\mathcal{P}$ is the state transition probability function,
$\mathcal{R}=\{R_i\}_{i=1}^N$ denotes the reward functions, and
$\gamma\in[0,1)$ is the discount factor.
At timestep $t$, the agents jointly execute
$\mathbf{a}^t=(a_1^t,\ldots,a_N^t)$,
which induces the transition
$s^{t+1}\sim\mathcal{P}(\cdot\mid s^t,\mathbf{a}^t)$.

Each agent $i$ aims to maximize its own expected discounted return
$J_i(\boldsymbol{\pi})=\mathbb{E}_{\boldsymbol{\pi},\mathcal{P}}\left[\sum_{t=0}^{T-1}\gamma^t R_i(s^t,\mathbf{a}^t,s^{t+1})\right]$,
where $\boldsymbol{\pi}=(\pi_1,\ldots,\pi_N)$ denotes the joint policy and $T$ is the episode horizon.

\subsection{Empirical Game-Theoretic Analysis}

In complex games with a prohibitively large policy space like robot soccer, it is infeasible to explicitly characterize the full strategic landscape. Empirical Game-Theoretic Analysis~\cite{wellman2006methods} provides a practical alternative by constructing a finite \textit{meta-game} over a population of learned policies. Specifically, each learned policy $\pi_i$ is treated as a pure strategy in the meta-game, and the current set of policies $\Pi={\pi_1,\ldots,\pi_K}$ forms the population. By simulating different combinations of policies in the {underlying MG}, we obtain an \textbf{empirical payoff matrix} that characterizes their interactions. The empirical payoff is estimated from head-to-head win rates.

A \textit{meta-policy} $\sigma$ specifies a probability distribution over the policies in the population and determines which policies are sampled as opponents. Given an opponent meta-policy $\sigma_{-i}$, a BR is a policy that maximizes the expected return against this distribution:
$\mathrm{BR}(\sigma_{-i}) = \arg\max_{\pi_i} \mathbb{E}_{\pi_{-i}\sim\sigma_{-i}}\left[J_i(\pi_i,\pi_{-i})\right]$.
A \textit{meta-solver} analyzes the empirical payoff matrix and produces such a meta-policy, e.g., by seeking a Nash equilibrium or a related solution concept. The resulting meta-policy determines the \textbf{opponent distribution} for subsequent policy training, against which the MARL algorithm learns an approximate BR.

This naturally leads to a two-level training procedure. The \textbf{outer loop} constructs and updates the empirical meta-game by evaluating the current population and using a meta-solver to determine the opponent distribution. The \textbf{inner loop} uses a MARL algorithm to learn an approximate BR against the resulting opponent distribution through interaction with the {underlying MG}. The newly learned policy is then added to the population, expanding the empirical game and enabling further strategic exploration.

\section{METHOD}

\begin{figure}[!t]
   \centering
   \includegraphics[width=\linewidth]{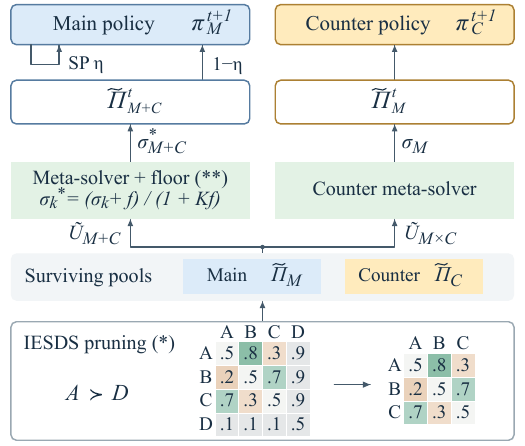}
   \caption{Overview of \(\mathrm{FXP}^{\ast}\) with balanced population evolution. The modifications of \(\mathrm{FXP}^{\ast}\), marked as (*) and (**), correspond to IESDS pruning and probability flooring, respectively, in Algorithm~\ref{alg:fxp_star}. \(A\succ D\) denotes that \(A\) strictly dominates \(D\).}
   \label{FXP}
   \vspace{-1.0em}
\end{figure}
To achieve effective robot soccer teamplay, we introduce an FXP modification, termed $\mathrm{FXP}^{*}$, for balanced population evolution, as described in Section~\ref{sec:balanced_population}. We further construct a hierarchical architecture for realizing teamplay with physically embodied humanoid agents. The hierarchical design of the high-level policy and the low-level skills is presented in Sections~\ref{sec:highlevel_arc} and~\ref{sec:lowlevel}, respectively.

\subsection{FXP with Balanced Population Evolution}
\label{sec:balanced_population}

Our objective is to achieve sustained policy improvement in multi-agent robot soccer under a limited training budget. Inspired by FXP~\cite{xu2023fxp}, we maintain a main population $\Pi_M$ and a counter population $\Pi_C$, and iteratively expand both populations with newly trained policies. The main policy is continuously trained to retain previously acquired capabilities and avoid the high cost of repeatedly training from scratch. The counter policies are independently trained against historical main policies to expose weaknesses that may remain unaddressed through SP alone.

At each iteration, empirical payoff matrices $U_{M+C}$ and $U_{M\times C}$ are constructed through game simulations, from which meta-policies $\sigma_{M+C}$ and $\sigma_M$ are obtained by meta-solvers. 
The new main policy $\pi_M^{t+1}$ is trained toward 
$\mathrm{BR}(\eta\pi_M^{t+1}+(1-\eta)\sigma_{M+C}\Pi_{M+C}^t)$,
combining SP with opponents sampled from the joint population, while the counter policy $\pi_C^{t+1}$ is trained toward $\mathrm{BR}(\sigma_M\Pi_M^t)$. 
The newly trained policies are then added to their respective populations, and the payoff matrices are updated for the next iteration~\cite{xu2023fxp}.

However, unmanaged population growth and imbalanced opponent sampling can increase computational overhead and hinder policy improvement, respectively. The computational cost of maintaining the empirical payoff matrix increases as the population grows, and retaining policies with limited strategic value can introduce unnecessary computational overhead. Although FXP proposes win-rate-based prioritized sampling to reduce the cost of computing the meta-policy~\cite{xu2023fxp}, payoff evaluation is the dominant cost in our settings. In each of the wheeled robot, G1, and Q1 settings, the amortized evaluation time per new policy pair is more than four orders of magnitude greater than the full-pool solve time (Table~\ref{tab:app_payoff_cost}). With previous matchup results cached, the number of new evaluations required for each added policy still grows linearly with the size of the active population. Therefore, reducing the number of required payoff evaluations is more important than accelerating the meta-solver in our settings.

More importantly, the matchup outcomes in the wheeled robot setting reveal a degenerate regime in which FXP policies predominantly draw against the rest of the population (Section~\ref{subsec:mobile}). Imbalanced opponent sampling can lead to disproportionate exposure to opponents with effective attacking strategies, favouring loss avoidance over the development of offensive capabilities. Under a limited training budget, this pattern may persist, limiting the effectiveness of cross-play.

To address these challenges, we introduce balanced population evolution through two complementary mechanisms. First, we prune dominated strategies from the policy population using IESDS~\cite{osborne1994course}.
Given the current restricted empirical game with population 
$\Pi=\{\pi_1,\ldots,\pi_K\}$, let $u(\pi_i,\pi_k)$ denote the empirical payoff of policy $\pi_i$ against $\pi_k$. 
A policy $\pi_i$ is strictly dominated by another policy $\pi_j$ if
\begin{equation}
\label{eq:strict-dominance}
u(\pi_j,\pi_k)>u(\pi_i,\pi_k),
\qquad \forall \pi_k\in\Pi.
\end{equation}

We denote this relation by $\pi_j\succ\pi_i$.
IESDS iteratively eliminates strictly dominated strategies until no further eligible strategy can be removed. The latest main and counter policies are retained.
In the current empirical meta-game, a strictly dominated policy cannot be a BR to any mixture over the active opponent pool and therefore receives zero probability in any Nash equilibrium. Such a policy would receive zero weight in the Nash meta-policy if retained, before applying the sampling floor.

Removing such strategies provides a low-cost form of population pruning, reducing the population size and the subsequent cost of payoff evaluation without eliminating strategies in the equilibrium support of the current restricted game.
This property, however, only holds for the current restricted game. A previously removed strategy may become useful after newly trained policies are introduced, so the pruning is not guaranteed to be lossless over future population expansions.
A retrospective analysis of plain FXP shows that policies identified for pruning receive positive meta-policy weights in only $4.2\%$ of subsequent policy--round pairs. These results suggest that population pruning offers a reasonable trade-off between computational efficiency and the retention of potentially useful strategies.

Second, we impose a minimum sampling probability on each surviving strategy. Inspired by the full-support meta-strategies in PSRO~\cite{lanctot2017unified}, we apply an additive sampling floor to the meta-policy obtained after dominance pruning.
Let $\sigma=(\sigma_1,\ldots,\sigma_K)$ denote the normalized meta-policy over the surviving population. 
We add a sampling floor $f$ to every strategy and renormalize:
\begin{equation}
\label{eq:additive-floor}
\sigma_i^{*}
=
\frac{\sigma_i+f}{1+Kf},
\qquad i=1,\ldots,K.
\end{equation}

The additive floor $f$ gives each opponent a sampling probability of at least $f/(1+Kf)$ within the population. Equivalently, the resulting distribution can be expressed as
\begin{equation}
\label{eq:uniform-mixture}
\sigma^{*}
=
(1-\alpha)\sigma
+
\alpha\,\mathrm{Uniform}(\Pi),
\qquad
\alpha=\frac{Kf}{1+Kf}.
\end{equation}

The sampling floor redistributes probability mass across the surviving population, reducing the sampling probabilities of strategies with original probabilities above $1/K$ and increasing those below $1/K$.
This balances payoff-based opponent prioritization with diverse opponent exposure, maintaining opportunities to learn offensive behaviours rather than excessively favouring loss avoidance when repeatedly facing opponents with effective attacking strategies.

Together, these two mechanisms constitute balanced population evolution in $\mathrm{FXP}^{*}$, reducing the computational overhead of population management while maintaining a balanced opponent distribution for effective policy training.

\begin{algorithm}[t]
\caption{FXP$^*$ with Balanced Population Evolution}
\label{alg:fxp_star}
\small
\begin{algorithmic}
\State \textbf{Input:} Initial active populations
$\Pi_M^1=\{\pi_M^1\}$ and $\Pi_C^1=\{\pi_C^1\}$, additive sampling floor $f$

\For{$t=1,2,\ldots,T$}
    \State Update $U_{M+C}$ and $U_{M\times C}$ by game simulations over the active pools
    \State $(\widetilde{\Pi}_M^t,\widetilde{\Pi}_C^t)
    \gets \mathrm{IESDS}(U_{M+C})$
    \hfill\makebox[2em][r]{(*)}
    \Statex $\triangleright$ Keep the latest main and counter policies.
    \State $\widetilde{\Pi}_{M+C}^t
    \gets \widetilde{\Pi}_M^t\cup\widetilde{\Pi}_C^t$
    \State $\widetilde{U}_{M+C}
    \gets U_{M+C}[\widetilde{\Pi}_{M+C}^t,\widetilde{\Pi}_{M+C}^t]$
    \State $\widetilde{U}_{M\times C}
    \gets U_{M\times C}[\widetilde{\Pi}_M^t,\widetilde{\Pi}_C^t]$
    \State $\sigma_{M+C}\gets
    \mathrm{meta\text{-}solver}(\widetilde{U}_{M+C})$
    \State $\sigma_{M+C}^{*}\gets\mathrm{Floor}(\sigma_{M+C},f)$
    \hfill\makebox[2em][r]{(**)}
    \State $(\sigma_M,\_)\gets\mathrm{meta\text{-}solver}(\widetilde{U}_{M\times C})$

    \For{many episodes}
        \State Update $\pi_M^{t+1}$ toward
        $\mathrm{BR}\bigl(\eta\pi_M^{t+1}
        +(1-\eta)\sigma_{M+C}^{*}\widetilde{\Pi}_{M+C}^{t}\bigr)$
        \State Update $\pi_C^{t+1}$ toward
        $\mathrm{BR}\bigl(\sigma_M\widetilde{\Pi}_M^t\bigr)$
    \EndFor

    \State $\Pi_M^{t+1}\gets\widetilde{\Pi}_M^t\cup\{\pi_M^{t+1}\}$
    \State $\Pi_C^{t+1}\gets\widetilde{\Pi}_C^t\cup\{\pi_C^{t+1}\}$
\EndFor

\State \textbf{Output:} $\Pi_M^{T+1},\Pi_C^{T+1}$
\end{algorithmic}
\end{algorithm}

\subsection{MARL Policy Architecture}
\label{sec:highlevel_arc}

Given the opponent distribution determined by $\mathrm{FXP}^{*}$, the MARL policy is optimized through interactions in the MG. At each decision step, the policy outputs an action $\mathbf{a}_i$ for direct control in wheeled robot soccer or atomic skill selection and execution in humanoid soccer (Sec.~\ref{sec:lowlevel}).

In cooperative multi-agent tasks, the effectiveness of an individual action depends on the actions of teammates. Intuitively, when two teammates are close to the ball, both $(\mathrm{Kick},\mathrm{Locomotion})$ and $(\mathrm{Locomotion},\mathrm{Kick})$ may maximize the expected team return, but the agents must select complementary actions to realize either optimal joint action. We therefore introduce inter-agent information flow into the policy architecture to facilitate coordinated decision-making. In particular, asymmetric information flow provides an explicit ordering to facilitate the selection of complementary actions.

To this end, we introduce CMA, which orders teammates by their distance to the ball, with the closest agent placed first. Agents later in the ordering incorporate messages from preceding agents, establishing a coordination convention that depends on the current game state rather than robot identity.

\begin{figure}[!t]
   \centering
   \includegraphics[width=\linewidth]{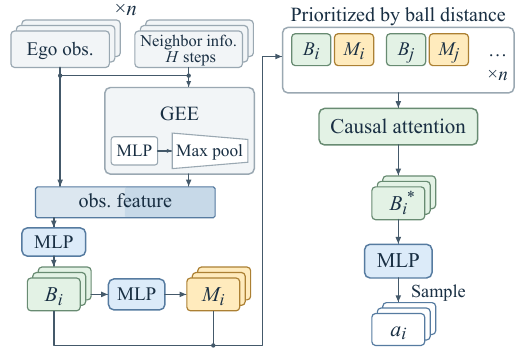}
   \caption{High-level policy with CMA. MLP denotes a multilayer perceptron. $n$ denotes the active team size. Local observations and $H$-step neighbor histories yield observation tokens $B_i$ and message tokens $M_i$, which are then processed through causal attention to incorporate signals from preceding teammates in nearest-to-ball order. The refined observation tokens are then used for high-level action prediction.}
   \label{high-level}
    \vspace{-1.0em}
\end{figure}

As illustrated in Fig.~\ref{high-level}, to accommodate variable team sizes, we employ the GEE~\cite{an2024solving} to pool neighbor features and concatenate them with each agent's ego observation. The resulting feature is transformed into an observation token $\mathbf{B}_i$ and a message token $\mathbf{M}_i$, with the latter serving as a dedicated latent representation for inter-agent communication. The interleaved tokens are processed by a two-layer Transformer with a causal attention mask, allowing each agent to incorporate messages from preceding teammates. The resulting observation tokens are passed to the policy head to produce $\mathbf{a}_i$. GEE pooling and inactive-token masking allow the same policy to support all nine team-size combinations with one to three players per side.

\subsection{Hierarchical Control and Atomic Skills}
\label{sec:atom_skills}
\label{sec:lowlevel}

\subsubsection{Wheeled Robot Soccer}
In the wheeled robot setting, the high-level policy
issues the action $\mathbf{a}_i=(v_x,v_y,\theta,k_x,k_y)$ at 12.5~Hz.
The commands $v_x$ and $v_y$ specify the
robot's forward and lateral velocities, and $\theta$ specifies its yaw rate.
The base and ball controllers run at the physics rate of 50~Hz. The base
tracks its commands through planar forces and a yaw torque. The commands
$k_x$ and $k_y$ specify a target ball velocity in the robot's frame. When the
ball is near the ground and within kicking range directly in front of the
robot, a proportional controller applies a planar force to track that velocity.

\subsubsection{Humanoid Soccer}
We pretrain three low-level skills for humanoid soccer:
Locomotion, Dribble, and Kick. The high-level action
$\mathbf{a}_i=(s_i,d_{x,i},d_{y,i})$ requests a skill through $s_i$ and specifies
its two-dimensional command $\mathbf{c}_i=(d_{x,i},d_{y,i})$ in the
robot's heading frame. The command specifies the desired walking velocity for
Locomotion, the desired ball velocity for Dribble, or the target position of the
ball for Kick. After checking the skill-switching safety conditions, the execution
interface activates skill $\hat{s}_i$ and encodes $\mathbf{c}_i$ as its low-level
command $\mathbf{c}_i^{\mathrm{low}}$. The active skill outputs a joint action
\begin{equation}
\label{eq:skill-policy}
\mathbf{u}_i=\pi_{\hat{s}_i}^{\mathrm{low}}
(\mathbf{o}_i,\mathbf{c}_i^{\mathrm{low}}),
\end{equation}
where $\mathbf{o}_i$ contains the proprioceptive and task-specific
state information required by the active skill, including the ball
state for ball-interaction skills. The high-level policy issues commands at
5~Hz. At 50~Hz, the low-level controller computes joint position targets
$\mathbf{q}_i^{\mathrm{tar}}=\mathbf{q}^{\mathrm{default}}+\mathbf{s}_q\odot\mathbf{u}_i$
using the default joint positions $\mathbf{q}^{\mathrm{default}}$ and per-joint
action scales $\mathbf{s}_q$. Proportional--derivative (PD) controllers track
these targets at the 200~Hz physics rate.

For \textbf{Locomotion}, \label{sec:locomotion} to encourage human-like locomotion, we train a score-matching motion prior (SMP)~\cite{mu2025smp} on short sequences of running motion retargeted to each robot. The prior learns to predict noise added to these sequences. During reinforcement learning, the frozen prior scores the robot's recent motion and contributes to the gait-training reward. For \textbf{Dribble}, \label{sec:dribble} we build on Locomotion pretraining and train with a reward for advancing the ball in the direction specified by $\mathbf{c}_i$ while keeping it within reach. The same SMP is retained to discourage excessive deviations from the learned locomotion distribution. The \textbf{Kick} policy \label{sec:kick} learns to kick the ball toward the target position specified by $\mathbf{c}_i$ through reference motion tracking and task-specific rewards. To facilitate smooth skill transitions, we initialize Kick from states sampled from Locomotion and Dribble rollouts. We align the sampled root pose with the first frame of a stitched reference that combines a locomotion approach with a kicking motion, while retaining the sampled joint positions and velocities. Motion-tracking rewards are disabled for the first 0.2~s after initialization to let the robot settle before tracking the reference. We further use two temporally localized smoothness rewards during Kick training.

We freeze the low-level policies before MARL training, allowing the high-level policy to learn to select and coordinate the pretrained skills. Appendix~\ref{app:skills} gives the skill observations in Table~\ref{tab:app_skill_obs}, the reward terms in Sections~\ref{app:skill_locomotion}--\ref{app:skill_kick}, and the training procedure in Section~\ref{app:skill_optimization}.

\subsection{Reward and Curriculum}

The reward combines sparse task rewards with auxiliary dense shaping rewards. Sparse rewards encourage goals while penalizing collisions and out-of-bounds events, while dense rewards such as ball-to-goal and robot-to-ball provide guidance during early training. No explicit rewards are designed for passing or other coordinated behaviors.

Given the increased complexity of humanoid soccer, we adopt a two-stage curriculum, training the humanoid teams first in attacking drills and then in full games. The drills include $1\mathrm{v}1$ duels as well as $2\mathrm{v}1$ and $3\mathrm{v}2$ attacks designed to encourage teammates to exploit their numerical advantage. In full games, each parallel environment independently samples one to three players for each team at initialization and keeps both team sizes fixed across episode resets. Within each matchup, wins advance the field and starting-position curricula, and losses move them back. As difficulty increases, the pitch grows longer, the goals narrow, and starting positions shift from near the opponent's goal to formations spread across the pitch. Appendix~\ref{app:humanoid_rewards} lists the reward terms and weights. Appendices~\ref{app:drill_initialization}--\ref{app:field_progression} describe the drill setups, team-size sampling, and progression of the field and starting positions.

\begin{figure*}[!t]
    \centering
    \includegraphics[width=\textwidth]{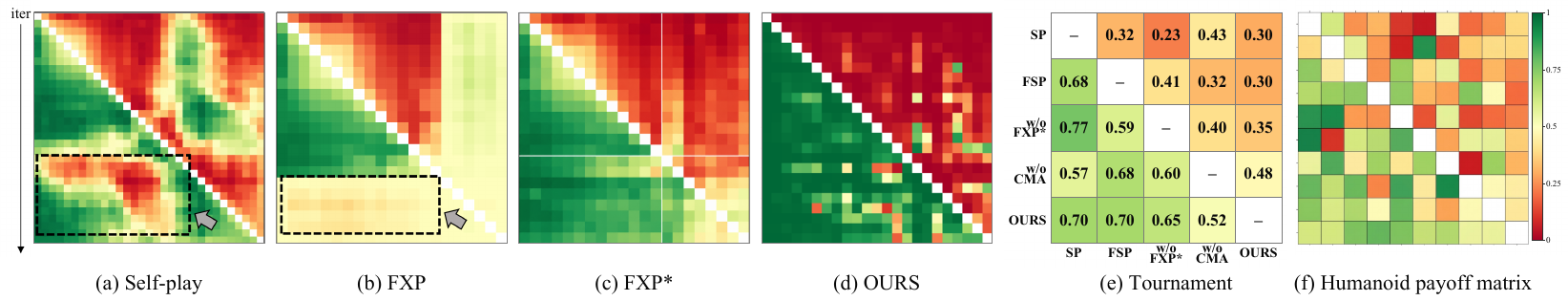}

    \caption{Pairwise policy evaluation in robot soccer. Panels (a--d) show heatmaps of pairwise match performance among policies ordered by training iteration for SP, FXP, FXP$^*$, and our full method (OURS) in wheeled robot soccer, respectively. Panel (e) compares five wheeled robot methods in a head-to-head tournament. Panel (f) shows pairwise match performance among the G1 main policies trained with OURS. All heatmaps report row-versus-column performance with win rate plus half draw rate. Scores in panel (e) are rounded to two decimal places.}
    \label{fig:pairwise_wdl}
    \vspace{-1.0em}
\end{figure*}

\begin{figure}[!t]
    \centering

    \includegraphics[width=\linewidth]{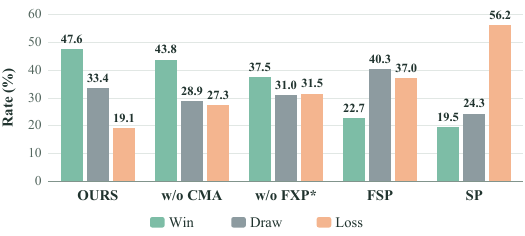}
    \caption{Wheeled robot tournament outcomes. Rates are computed per opponent
    over all completed games and then averaged equally across opponents. Percentages are rounded to one decimal place.}
    \label{avg-winrate}

    \vspace{0.8em}

    \begin{minipage}{\linewidth}
    \centering\small
    \captionsetup{type=table}
    \caption{Wheeled robot evaluation against $\pi_{\mathrm{final}}$ 
    and $\sigma_{\mathrm{pre}}$. Each row reports outcomes for the 
    first-listed policy over 1,024 3v3 games, with 512 games on each 
    side.}
    \label{tab:fxp_pre_mix}
    \begin{tabular*}{\linewidth}{@{}l@{\extracolsep{\fill}}rrr@{}}
        \hline
        Matchup & Win (\%) & Draw (\%) & Loss (\%) \\
        \hline
        OURS vs. $\pi_{\mathrm{final}}$ & 13.7 & 86.0 & 0.3 \\
        OURS vs. $\sigma_{\mathrm{pre}}$ & 42.5 & 52.5 & 5.0 \\
        $\pi_{\mathrm{pre}}$ vs. $\sigma_{\mathrm{pre}}$ & 14.6 & 68.6 & 16.8 \\
        $\pi_{\mathrm{final}}$ vs. $\sigma_{\mathrm{pre}}$ & 0.2 & 95.9 & 3.9 \\
        \hline
    \end{tabular*}
\end{minipage}
\end{figure}

\section{EXPERIMENT}
\subsection{Experimental Settings}

In this section, we evaluate the proposed framework from three perspectives: (1) its overall effectiveness in multi-agent soccer, (2) the contribution of its key components, (3) and the resulting coordination behaviors under humanoid embodiment. We first conduct quantitative comparisons and ablation studies in the controlled wheeled robot setting and then transfer the framework to physically simulated humanoid soccer and further analyze the resulting coordination behaviors.

\subsection{Wheeled Robot Soccer}
\label{subsec:mobile}

For the wheeled robot experiments, we build on the MARLadona framework~\cite{li2025marladona} and retain its task formulation. We replace the training procedure and policy architecture with our approach.

\subsubsection{Environment}

The wheeled robot setting provides a controlled testbed for evaluating multi-agent teamplay. The robot is modeled as a holonomic agent with a floating base, while the kicking command is mapped to ball velocity and applied through a proportional controller. Thus, ball interaction is abstracted from explicit robot--ball physical contact, resulting in relatively stable and deterministic low-level execution for a given high-level command.

\subsubsection{Experimental Setup}

Based on the original MARLadona policy architecture, we consider four training approaches: SP (original MARLadona), FSP with uniform sampling of historical opponents, FXP, and FXP$^*$. We further introduce CMA into SP (w/o FXP$^*$) and FXP$^*$ (OURS), with the original MARLadona trained with FXP$^*$ serving as the variant without CMA (w/o CMA).

We first compare population evolution under SP, FXP, FXP$^*$, and OURS in Fig.~\ref{fig:pairwise_wdl}(a--d), followed by a detailed analysis of policy degradation in plain FXP and an empirical assessment of dominance pruning. Finally, we conduct a head-to-head tournament among SP, FSP, w/o CMA, w/o FXP$^*$, and OURS to evaluate overall competitive performance and the contribution of each component. SP advances to the next iteration when the win--loss rate difference exceeds 75 percentage points over the latest 250 training games. All population-based variants use SP warm-up.

\subsubsection{Results and Analysis}

Figure~\ref{fig:pairwise_wdl}(a--d) compares successive policies in the four policy populations in the wheeled robot setting. SP training encounters severe non-transitive cycles. Plain FXP enters an overly conservative regime. The last main policy shown in Fig.~\ref{fig:pairwise_wdl}(b) averages a $97.6\%$ draw rate against the SP warm-up policies and earlier main policies. Individual matchup draw rates range from $92.5\%$ to $100\%$. FXP$^*$ and our full method both exhibit less pronounced non-transitive cycles than SP and develop more active attacking play than plain FXP.

To further investigate this shift, we fix the historical-opponent meta-policy $\sigma_{\mathrm{pre}}$ used in the FXP iteration in which policy degradation occurred. We denote the main policy at the start of this iteration (obtained from the preceding iteration) as $\pi_{\mathrm{pre}}$ and the final FXP main policy as $\pi_{\mathrm{final}}$. Against this mixture, the win rate drops from $14.6\%$ for $\pi_{\mathrm{pre}}$ to $0.2\%$ for $\pi_{\mathrm{final}}$, while the draw rate increases from $68.6\%$ to $95.9\%$. Although the initial policy has a non-negligible probability of winning against this opponent mixture, further training reduces its loss rate at the expense of nearly all winning opportunities, without improving the overall match score. This suggests that reducing the risk of conceding may be easier to learn than creating additional scoring opportunities under the given opponent distribution. In contrast, OURS achieves a win rate of $42.5\%$ against the same mixture (Table~\ref{tab:fxp_pre_mix}).

\begin{table}[!t]
    \centering
    \caption{Unitree G1 match outcomes in simulation (\%). Percentages are rounded to one decimal place.}
    \label{tab:humanoid_quantitative}

    \begin{tabular}{lccc}
        \hline
        \textbf{Comparison} & \textbf{Win} & \textbf{Draw} & \textbf{Loss} \\
        \hline
        OURS vs. MAPPO+FSP & 56.8 & 10.8 & 32.4 \\
        OURS vs. OURS (SP) & 49.0 & 18.4 & 32.7 \\
        \hline
    \end{tabular}
\end{table}

To assess the cost of pruning, we replayed strict dominance elimination after each round of plain FXP and examined the meta-policy weights of the removed strategies in subsequent rounds using the full unpruned empirical game. Only $4.2\%$ of subsequent evaluations assigned positive weights to previously pruned policies, suggesting that population pruning offers a reasonable trade-off between computational efficiency and the retention of potentially useful strategies.

Our full method scores above $0.5$ against all four opponents in Figure~\ref{fig:pairwise_wdl}(e). It achieves the highest mean tournament score at $0.643$, followed by the variants without CMA at $0.582$ and without FXP$^*$ at $0.530$. Figure~\ref{avg-winrate} reports win, draw, and loss rates averaged across opponents. Our full method achieves the highest win rate of $47.6\%$ and the lowest loss rate of $19.1\%$. Removing CMA lowers the win rate by $3.8$ percentage points and raises the loss rate by $8.2$ points. Removing $\mathrm{FXP}^{*}$ produces a larger drop in tournament performance, lowering the win rate by $10.1$ points and raising the loss rate by $12.4$ points. The variant without $\mathrm{FXP}^{*}$ still achieves a win rate of $37.5\%$, $14.8$ percentage points above FSP.

\subsection{Humanoid Soccer Setting}
\label{subsec:humanoid}

\begin{figure*}[!t]
    \centering
    \includegraphics[width=\linewidth]{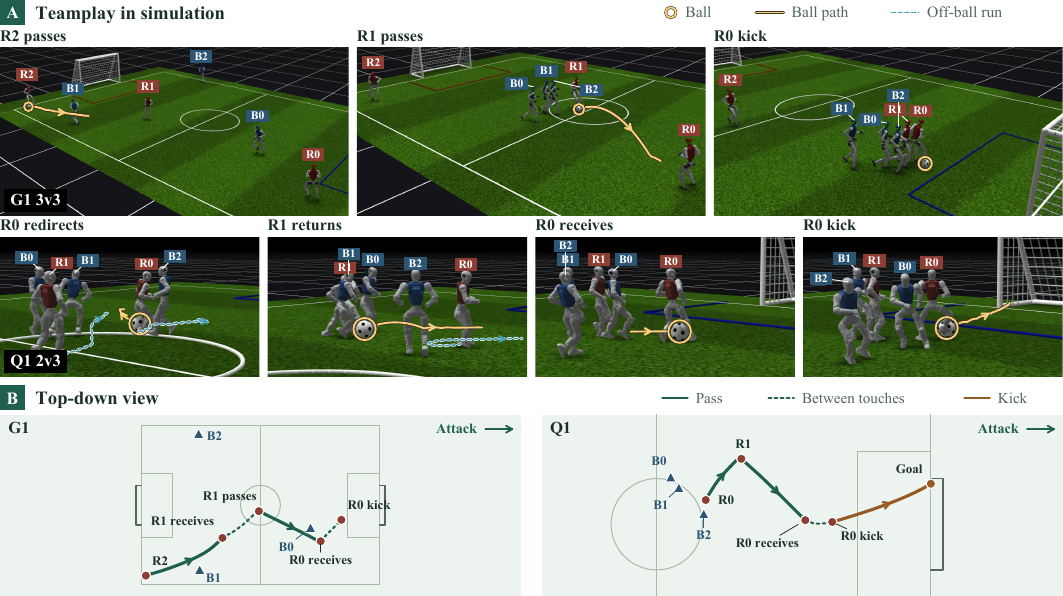}
    \caption{Humanoid teamplay and measured ball paths. In G1, two passes set up R0's kick. In Q1, R0 scores from R1's return pass. R and B denote red and blue players, respectively. Blue triangles mark defenders at first contact.}
    \label{fig:humanoid_results}
\end{figure*}

In this setting, we evaluate our framework in physically simulated humanoid soccer, comparing its teamplay performance with representative baselines and analyzing the coordination behaviors that emerge during training. We focus on both quantitative performance and qualitative evidence of coordinated passing and tactical off-ball movement under whole-body humanoid dynamics.

\subsubsection{Environment}


{We use mjlab~\cite{zakka2026mjlab} to simulate 512 humanoid soccer matches in parallel with MuJoCo Warp.} Both teams in each match use the same humanoid model, either the Unitree G1 or the QYRO Q1. In full games, each team is assigned one to three active players at environment initialization. Active robots and the ball are randomly initialized within valid formations and regions. Appendix~\ref{app:episode_rules} describes the match rules.

\subsubsection{Experimental Setup}

We compare our method with MAPPO+FSP and our SP variant, OURS(SP), using simulated Unitree G1 humanoids on both teams. OURS(SP) uses SP throughout training while keeping the same hierarchical architecture and CMA. Our full method uses SP in the attacking drills and switches to FXP$^*$ for full games. MAPPO+FSP uses FSP in both stages.

We trained our full method on four NVIDIA A100 graphics processing units with 40~GB each per run. On G1, the attacking drills took 26.7~h and full-game training took 54.5~h. On Q1, the attacking drills for the rollout in Fig.~\ref{fig:humanoid_results} took 25.2~h, and a separate 15-round full-game run took 32.6~h.


\subsubsection{Results and Analysis}

\paragraph{Quantitative Results}



Figure~\ref{fig:pairwise_wdl}(f) shows competitive progress in the G1 main population trained with our full method. Although a few non-transitive interactions occur, later policies generally outperform earlier ones, indicating relatively steady improvement over training. Over all completed games in the baseline comparisons, our method achieves a 56.8\% win rate against MAPPO+FSP and a 49.0\% win rate against the SP variant (Table~\ref{tab:humanoid_quantitative}).

\paragraph{Qualitative Results}

Beyond match outcomes, Fig.~\ref{fig:humanoid_results} shows contact frames in panel A and the corresponding ball paths in panel B. In G1 3v3, a passing sequence spans the pitch. In Q1 2v3, teammates combine passing with forward runs, and R0 scores from R1's return pass despite being outnumbered. Passing and tactical off-ball movement carry no explicit reward during training and emerge through multi-agent interaction.



\section{CONCLUSIONS}

We presented a hierarchical population-based learning framework for coordinated multi-agent soccer teamplay. At the strategy level, FXP\(^*\) introduces balanced population evolution through dominance pruning and sampling probability redistribution, supporting effective and efficient policy training under a limited training budget. At the coordination level, CMA introduces a state-dependent ordering among teammates, enabling later agents to condition their decisions on latent signals from earlier agents. Together with a shared library of pretrained low-level skills, these components bridge population-based team strategy learning and physically executable humanoid behaviors.

The proposed method achieves the highest mean tournament score among the evaluated methods in the wheeled robot setting, while ablations confirm complementary contributions from FXP\(^*\) and CMA. {
We further instantiate the framework in physically simulated 3v3 humanoid soccer, where the learned policies exhibit coordinated passing and tactical off-ball movement while maintaining smooth transitions between whole-body skills.
} These results suggest that population-based strategic learning and implicit inter-agent signaling can provide an effective route toward coordinated teamplay in physically feasible multi-agent systems.

The current system nevertheless remains limited by the expressiveness of its low-level skill library and by the implicit nature of the learned communication. Extending the framework with richer humanoid skills in the real world and more stable or interpretable signaling structures is a natural direction for future work. In addition, training multi-agent humanoid soccer policies remains computationally expensive. Our humanoid evaluation therefore focuses on transferring the framework and comparing head-to-head win rates against baselines, without repeating the full set of experiments and ablations conducted in the wheeled robot setting. Focusing on improving training efficiency to enable more systematic evaluation would be an exciting avenue for future research.

\bibliographystyle{IEEEtran}
\bibliography{ref}

@inproceedings{li2025marladona,
  title={{MARLadona} -- Towards cooperative team play using multi-agent reinforcement learning},
  author={Li, Zichong and Bjelonic, Filip and Klemm, Victor and Hutter, Marco},
  booktitle={2025 IEEE international conference on robotics and automation (ICRA)},
  pages={15014--15020},
  year={2025},
  organization={IEEE}
}

@article{an2024solving,
  title={Solving Multi-Entity Robotic Problems Using Permutation Invariant Neural Networks},
  author={An, Tianxu and Lee, Joonho and Bjelonic, Marko and De Vincenti, Flavio and Hutter, Marco},
  journal={arXiv preprint arXiv:2402.18345},
  year={2024}
}

@inproceedings{su2025toward,
  title={Toward real-world cooperative and competitive soccer with quadrupedal robot teams},
  author={Su, Zhi and Gao, Yuman and Lukas, Emily and Li, Yunfei and Cai, Jiaze and Tulbah, Faris and Gao, Fei and Yu, Chao and Li, Zhongyu and Wu, Yi and Sreenath, Koushil},
  booktitle={Proceedings of the 9th Conference on Robot Learning},
  series={Proceedings of Machine Learning Research},
  volume={305},
  pages={4723--4742},
  year={2025}
}

@inproceedings{yu2022surprising,
  title={The Surprising Effectiveness of {PPO} in Cooperative Multi-Agent Games},
  author={Yu, Chao and Velu, Akash and Vinitsky, Eugene and Gao, Jiaxuan and Wang, Yu and Bayen, Alexandre and Wu, Yi},
  booktitle={Advances in Neural Information Processing Systems},
  volume={35},
  pages={24611--24624},
  year={2022},
  doi={10.52202/068431-1787}
}

@article{vinyals2019grandmaster,
  title={Grandmaster level in {StarCraft II} using multi-agent reinforcement learning},
  author={Vinyals, Oriol and Babuschkin, Igor and Czarnecki, Wojciech M. and Mathieu, Micha{\"e}l and Dudzik, Andrew and Chung, Junyoung and Choi, David H. and Powell, Richard and Ewalds, Timo and Georgiev, Petko and Oh, Junhyuk and Horgan, Dan and Kroiss, Manuel and Danihelka, Ivo and Huang, Aja and Sifre, Laurent and Cai, Trevor and Agapiou, John P. and Jaderberg, Max and Vezhnevets, Alexander S. and Leblond, R{\'e}mi and Pohlen, Tobias and Dalibard, Valentin and Budden, David and Sulsky, Yury and Molloy, James and Paine, Tom L. and Gulcehre, Caglar and Wang, Ziyu and Pfaff, Tobias and Wu, Yuhuai and Ring, Roman and Yogatama, Dani and W{\"u}nsch, Dario and McKinney, Katrina and Smith, Oliver and Schaul, Tom and Lillicrap, Timothy and Kavukcuoglu, Koray and Hassabis, Demis and Apps, Chris and Silver, David},
  journal={Nature},
  volume={575},
  number={7782},
  pages={350--354},
  year={2019},
  doi={10.1038/s41586-019-1724-z}
}

@article{hasselbring2026bhuman,
  title={{B-Human} '26 - Scalable Team Play up to 11 vs. 11},
  author={Hasselbring, Arne and Laue, Tim and R{\"o}fer, Thomas and Reichenberg, Philip},
  journal={arXiv preprint arXiv:2610.14733},
  year={2026},
  doi={10.48550/arXiv.2610.14733}
}

@article{peng2017multiagent,
  title={Multiagent bidirectionally-coordinated nets: Emergence of human-level coordination in learning to play {StarCraft} combat games},
  author={Peng, Peng and Wen, Ying and Yang, Yaodong and Yuan, Quan and Tang, Zhenkun and Long, Haitao and Wang, Jun},
  journal={arXiv preprint arXiv:1703.10069},
  year={2017}
}

@article{busoniu2008surveyofmarl,
  title={A comprehensive survey of multiagent reinforcement learning},
  author={Busoniu, Lucian and Babuska, Robert and De Schutter, Bart},
  journal={IEEE Transactions on Systems, Man, and Cybernetics, Part C (Applications and Reviews)},
  volume={38},
  number={2},
  pages={156--172},
  year={2008},
  publisher={IEEE}
}

@inproceedings{wellman2006methods,
  title={Methods for empirical game-theoretic analysis (extended abstract)},
  author={Wellman, Michael P},
  booktitle={Proceedings of the 21st National Conference on Artificial Intelligence},
  pages={1552--1555},
  year={2006}
}

@article{liu2022motor,
  title={From motor control to team play in simulated humanoid football},
  author={Liu, Siqi and Lever, Guy and Wang, Zhe and Merel, Josh and Eslami, SM Ali and Hennes, Daniel and Czarnecki, Wojciech M and Tassa, Yuval and Omidshafiei, Shayegan and Abdolmaleki, Abbas and others},
  journal={Science Robotics},
  volume={7},
  number={69},
  pages={eabo0235},
  year={2022},
  publisher={American Association for the Advancement of Science}
}

@inproceedings{lin2023tizero,
  title={{TiZero}: Mastering multi-agent football with curriculum learning and self-play},
  author={Lin, Fanqi and Huang, Shiyu and Pearce, Tim and Chen, Wenze and Tu, Wei-Wei},
  booktitle={Proceedings of the 22nd International Conference on Autonomous Agents and Multiagent Systems},
  pages={67--76},
  year={2023}
}

@article{huang2021tikick,
  title={{TiKick}: Towards playing multi-agent football full games from single-agent demonstrations},
  author={Huang, Shiyu and Chen, Wenze and Zhang, Longfei and Xu, Shizhen and Li, Ziyang and Zhu, Fengming and Ye, Deheng and Chen, Ting and Zhu, Jun},
  journal={arXiv preprint arXiv:2110.04507},
  year={2021}
}

@inproceedings{kurach2020grf,
  title={{Google Research Football}: A novel reinforcement learning environment},
  author={Kurach, Karol and Raichuk, Anton and Sta{\'n}czyk, Piotr and Zaj{\k{a}}c, Micha{\l} and Bachem, Olivier and Espeholt, Lasse and Riquelme, Carlos and Vincent, Damien and Michalski, Marcin and Bousquet, Olivier and Gelly, Sylvain},
  booktitle={Proceedings of the AAAI conference on artificial intelligence},
  volume={34},
  number={04},
  pages={4501--4510},
  year={2020},
  doi={10.1609/aaai.v34i04.5878}
}

@inproceedings{wang2026dribble,
  title={{Dribble Master}: Learning Agile Humanoid Dribbling through Legged Locomotion},
  author={Wang, Zhuoheng and Zhou, Jinyin and Wu, Qi},
  booktitle={2026 IEEE International Conference on Robotics and Automation (ICRA)},
  pages={5845--5852},
  year={2026},
  doi={10.1109/ICRA57385.2026.11697201}
}

@inproceedings{xu2026striker,
  title={Learning Agile Striker Skills for Humanoid Soccer Robots from Noisy Sensory Input},
  author={Xu, Zifan and Seo, Myoungkyu and Lee, Dongmyeong and Fu, Hao and Hu, Jiaheng and Cui, Jiaxun and Jiang, Yuqian and Wang, Zhihan and Brund, Anastasiia and Biswas, Joydeep and Stone, Peter},
  booktitle={2026 IEEE International Conference on Robotics and Automation (ICRA)},
  pages={1871--1878},
  year={2026},
  doi={10.1109/ICRA57385.2026.11697523}
}

@article{kong2026kick,
  title={Learning soccer skills for humanoid robots: A progressive perception-action framework},
  author={Kong, Jipeng and Liu, Xinzhe and Lin, Yuhang and Han, Jinrui and Shi, Jiyuan and Schwertfeger, S{\"o}ren and Bai, Chenjia and Li, Xuelong},
  journal={arXiv preprint arXiv:2602.05310},
  year={2026}
}

@article{wang2026reactive,
  title={Learning vision-driven reactive soccer skills for humanoid robots},
  author={Wang, Yushi and Luo, Changsheng and Chen, Penghui and Liu, Jianran and Sun, Weijian and Guo, Tong and Yang, Kechang and Hu, Biao and Zhang, Yangang and Zhao, Mingguo},
  journal={Science Robotics},
  volume={11},
  number={117},
  pages={eaed1152},
  year={2026},
  doi={10.1126/scirobotics.aed1152}
}

@article{ren2026goalkeeper,
  title={Humanoid Goalkeeper: Learning From Position Conditioned Task-Motion Constraints},
  author={Ren, Junli and Long, Junfeng and Huang, Tao and Wang, Huayi and Wang, Zirui and Jia, Feiyu and Zhang, Wentao and Wang, Jingbo and Luo, Ping and Pang, Jiangmiao},
  journal={IEEE Robotics and Automation Letters},
  volume={11},
  number={12},
  pages={14820--14827},
  year={2026},
  doi={10.1109/LRA.2026.3744965}
}

@inproceedings{ye2026skillx,
  title={{SkillX}: Unified Multi-Skill Policy Learning for Humanoid Soccer},
  author={Ye, Zhangchen and Ruan, Enxuan and Bao, Yifei and Huang, Runhan and Yang, Jiankun and Jin, Jiakang and Huo, Yixiao and Wang, Pengyuan and Han, Yinan and Huang, Huaxing and Cui, Wenhao and Li, Yiming and Tian, Xiaoyu},
  booktitle={10th Conference on Robot Learning (CoRL)},
  year={2026},
  url={https://openreview.net/forum?id=cHCwUratwL}
}

@inproceedings{sukhbaatar2016learning,
  title={Learning multiagent communication with backpropagation},
  author={Sukhbaatar, Sainbayar and Szlam, Arthur and Fergus, Rob},
  booktitle={Advances in Neural Information Processing Systems},
  volume={29},
  year={2016}
}

@article{nadiri2025swarm,
  title={Swarm intelligence for collaborative play in humanoid soccer teams},
  author={Nadiri, Farzad and Rad, Ahmad B},
  journal={Sensors},
  volume={25},
  number={11},
  pages={3496},
  year={2025},
  publisher={MDPI}
}

@incollection{akiyama2013helios,
  title={{HELIOS} Base: An open source package for the {RoboCup} soccer {2D} simulation},
  author={Akiyama, Hidehisa and Nakashima, Tomoharu},
  booktitle={{RoboCup} 2013: Robot World Cup XVII},
  pages={528--535},
  year={2014},
  doi={10.1007/978-3-662-44468-9_46},
  publisher={Springer}
}

@article{smit2023scaling,
  title={Scaling multi-agent reinforcement learning to full 11 versus 11 simulated robotic football},
  author={Smit, Andries and Engelbrecht, Herman A and Brink, Willie and Pretorius, Arnu},
  journal={Autonomous Agents and Multi-Agent Systems},
  volume={37},
  number={1},
  pages={20},
  year={2023},
  publisher={Springer}
}

@inproceedings{todorov2012mujoco,
  title={{MuJoCo}: A physics engine for model-based control},
  author={Todorov, Emanuel and Erez, Tom and Tassa, Yuval},
  booktitle={2012 IEEE/RSJ international conference on intelligent robots and systems},
  pages={5026--5033},
  year={2012},
  organization={IEEE}
}

@inproceedings{czarnecki2020realgame,
  title={Real world games look like spinning tops},
  author={Czarnecki, Wojciech M and Gidel, Gauthier and Tracey, Brendan and Tuyls, Karl and Omidshafiei, Shayegan and Balduzzi, David and Jaderberg, Max},
  booktitle={Advances in Neural Information Processing Systems},
  volume={33},
  pages={17443--17454},
  year={2020}
}

@inproceedings{heinrich2015fsp,
  title={Fictitious self-play in extensive-form games},
  author={Heinrich, Johannes and Lanctot, Marc and Silver, David},
  booktitle={International conference on machine learning},
  pages={805--813},
  year={2015},
  organization={PMLR}
}

@inproceedings{xu2023fxp,
  title={Fictitious cross-play: Learning global {Nash} equilibrium in mixed cooperative-competitive games},
  author={Xu, Zelai and Liang, Yancheng and Yu, Chao and Wang, Yu and Wu, Yi},
  booktitle={Proceedings of the 22nd International Conference on Autonomous Agents and Multiagent Systems},
  pages={1053--1061},
  year={2023}
}

@incollection{littman1994markov,
  title={Markov games as a framework for multi-agent reinforcement learning},
  author={Littman, Michael L},
  booktitle={Machine learning proceedings 1994},
  pages={157--163},
  year={1994},
  publisher={Elsevier}
}

@inproceedings{lanctot2017unified,
  title={A unified game-theoretic approach to multiagent reinforcement learning},
  author={Lanctot, Marc and Zambaldi, Vinicius and Gruslys, Audrunas and Lazaridou, Angeliki and Tuyls, Karl and P{\'e}rolat, Julien and Silver, David and Graepel, Thore},
  booktitle={Advances in Neural Information Processing Systems},
  volume={30},
  year={2017}
}

@article{mu2025smp,
  title={{SMP}: Reusable score-matching motion priors for physics-based character control},
  author={Mu, Yuxuan and Zhang, Ziyu and Shi, Yi and Yang, Dun and Matsumoto, Minami and Imamura, Kotaro and Tevet, Guy and Guo, Chuan and Taylor, Michael and Shu, Chang and Xi, Pengcheng and Peng, Xue Bin},
  journal={ACM Transactions on Graphics},
  volume={45},
  number={4},
  pages={1--21},
  doi={10.1145/3811282},
  year={2026}
}

@article{harvey2020robust,
  author = {Harvey, F{\'e}lix G. and Yurick, Mike and Nowrouzezahrai, Derek and Pal, Christopher},
  title = {Robust Motion In-Betweening},
  journal = {ACM Transactions on Graphics},
  volume = {39},
  number = {4},
  year = {2020},
  doi = {10.1145/3386569.3392480}
}

@book{osborne1994course,
  author={Osborne, Martin J. and Rubinstein, Ariel},
  title={A Course in Game Theory},
  publisher={MIT Press},
  year={1994}
}

@article{schulman2017ppo,
  author={Schulman, John and Wolski, Filip and Dhariwal, Prafulla and Radford, Alec and Klimov, Oleg},
  title={Proximal Policy Optimization Algorithms},
  journal={arXiv preprint arXiv:1707.06347},
  year={2017}
}

@inproceedings{schulman2016gae,
  author={Schulman, John and Moritz, Philipp and Levine, Sergey and Jordan, Michael I. and Abbeel, Pieter},
  title={High-Dimensional Continuous Control Using Generalized Advantage Estimation},
  booktitle={4th International Conference on Learning Representations (ICLR)},
  year={2016}
}

@article{zakka2026mjlab,
  author={Zakka, Kevin and Liao, Qiayuan and Yi, Brent and Le Lay, Louis and Sreenath, Koushil and Abbeel, Pieter},
  title={{mjlab}: A Lightweight Framework for {GPU}-Accelerated Robot Learning},
  journal={arXiv preprint arXiv:2601.22074},
  year={2026}
}

\clearpage
\appendices
\section*{Appendices}
Appendix~\ref{app:skills} describes the three atomic skills used in humanoid soccer. We train Locomotion, Dribble, and Kick separately for G1 and Q1. We freeze these controllers during high-level team training.
Appendices~\ref{app:marl} and~\ref{app:curriculum} describe the humanoid soccer environment and training curriculum. Appendix~\ref{app:physics} gives the simulation parameters and skill training perturbations.
Appendix~\ref{app:population_parameters} gives the opponent-sampling and payoff-evaluation settings.

\begin{strip}
\section{Atomic Skills for Humanoid Soccer}
\label{app:skills}
\centering
\smallskip
\includegraphics[width=\textwidth]{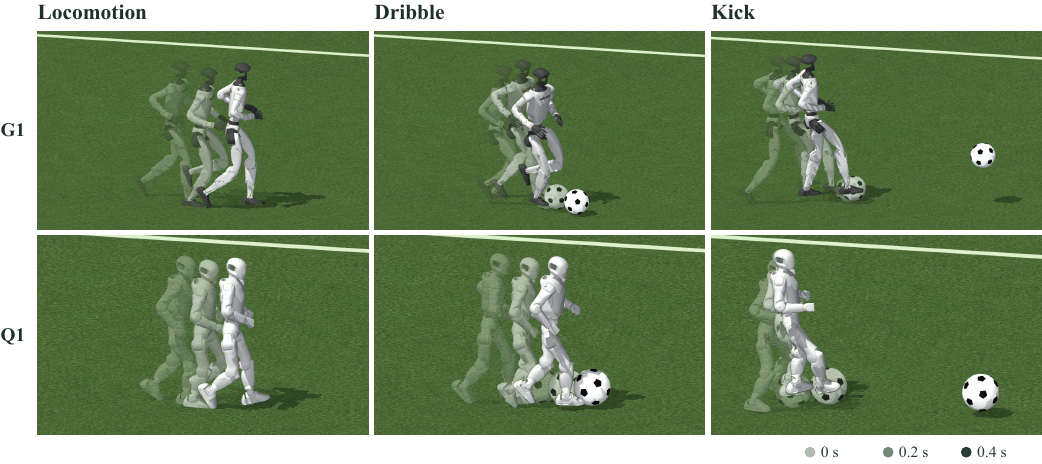}
\captionof{figure}{Atomic skills on G1 and Q1. Each panel overlays three
recorded states at 0, 0.2, and 0.4~s in a fixed camera view, with increasing
opacity over time. During Dribble, the ball stays close to the advancing
robot. During Kick, the strike sends the ball forward.}
\label{fig:app_atomic_skills}
\end{strip}

\subsection{Control Hierarchy and Skill Observations}
G1 has $J=29$ actuated joints and Q1 has $J=22$. On both robots, each
skill predicts one action $u_j$ per joint. The low-level controller converts
these actions to position targets using the skill's reference posture
$\mathbf q^{\mathrm{default}}$ and per-joint scales $\mathbf s_q$,
\begin{equation}
 \mathbf{q}^{\mathrm{tar}}=\mathbf{q}^{\mathrm{default}}+\mathbf{s}_q\odot\mathbf{u}.
\end{equation}

The team policy selects a skill and issues a command at 5~Hz. The skill
updates joint targets at 50~Hz, and the joint PD controllers track them at
the 200~Hz physics rate. Figure~\ref{fig:app_atomic_skills} shows the three
skills on both robots.

\begin{table}[!b]
\centering\small
\caption{Single-frame actor input dimensions during team-policy training, including the encoded skill commands.}
\label{tab:app_skill_obs}
\begin{tabular}{lrr}
\hline
Skill & G1 inputs & Q1 inputs\\\hline
Locomotion & 98 & 80\\
Dribble & 104 & 83\\
Kick & 169 & 134\\\hline
\end{tabular}
\end{table}

Locomotion and Dribble observe base linear and angular velocity, projected
gravity, joint position offsets, joint velocities, and the previous joint
action. Together these contribute $9+3J$ values. Locomotion adds two command features
on G1 and five on Q1 using the encoding described in Appendix~\ref{app:skill_commands}.

Dribble adds a two-component command and the ball's three-dimensional
position and velocity, both expressed in the robot's body frame.

Kick observes the reference and measured joint positions and velocities
and the previous joint action, for a total of $5J$ joint-dependent inputs.
The other 24 inputs describe the reference torso pose relative to the
current torso (3 position and 6 orientation values), base linear and
angular velocity (6), the kick target (2), ball position and velocity (6),
and the reference motion identifier (1). The seven additional joints on
G1 therefore account for all 35 additional Kick inputs in
Table~\ref{tab:app_skill_obs}.

\subsection{Skill Commands on G1 and Q1}
\label{app:skill_commands}

\paragraph{Locomotion}
\skillrevision{The command $\mathbf{c}_i$ specifies forward and lateral walking
velocity in the robot's frame, capped at 2~m/s. Speeds below 0.5~m/s request
standing.} Q1 encodes it as the unit travel direction, speed, and facing direction
aligned with travel, giving $2+1+2$ actor inputs.

\paragraph{Dribble}
\skillrevision{We express the desired ball motion in the robot's forward and
lateral directions. In the velocity command, the ball speed is limited to
2~m/s and the direction lies in the forward half-plane.}

\paragraph{Kick}
On both robots the high-level command specifies a destination for the
ball. Its direction sets the kick bearing and its magnitude sets the
nominal distance from the anticipated contact point, between 3 and 10~m.
The skill receives the horizontal displacement from the robot to this
destination in body coordinates.

\subsection{Locomotion and Motion-Prior Guidance}
\label{app:skill_locomotion}
We train a separate SMP for each embodiment
following Mu et al.~\cite{mu2025smp}. We retarget running motions from the Ubisoft La Forge Animation Dataset (LAFAN1)~\cite{harvey2020robust}
to the robot and divide the trajectories into windows of ten frames at
50~Hz. Each frame records root pose, root linear and angular velocities,
joint angles, and the positions of five body landmarks. This gives 59
features per frame for G1 and 52 for Q1. We normalize the features,
add Gaussian noise at a randomly sampled diffusion step, and train a
denoising Transformer to predict the added noise by minimizing its mean
absolute prediction error.

We freeze the denoiser during reinforcement learning. For each recent
motion window, we measure its mean squared noise-prediction error $e_k$
at diffusion steps $\mathcal K=\{8,15,22\}$. On both robots, the gait
objective rewards tracking the commanded walking velocity and uses the
motion prior to favor realistic gaits. A smaller prediction error gives
a larger motion-prior reward.

\subsection{Dribble Objectives and Ball Initialization}
For both robots, we train Dribble with
\skillrevision{proximal policy optimization (PPO)~\cite{schulman2017ppo}}.
To warm-start the actor, we retain the pretrained weights for shared
observations, map the command channels to the Dribble input layout, and
initialize the first-layer weights for new ball observations to zero before
fine-tuning. The task reward combines ball-velocity
tracking, retention in front of the robot, progress along the commanded
direction, and facing alignment (Table~\ref{tab:app_dribble_reward}).
The retention score $P$ favors keeping the ball in front of the feet.
Forward ball motion gates the retention and facing terms. For Dribble, let
$\widetilde e_k$ denote $e_k$ divided by its running mean at diffusion step
$k$, and let $w_s$ denote the motion-prior scale. The motion guidance
factor is
\begin{equation}
 r_{\mathrm{SMP}}=\exp\!\left(-\frac{w_s}{|\mathcal K|}
   \sum_{k\in\mathcal K}\widetilde e_k\right).
\end{equation}

We multiply the task reward by $r_{\mathrm{SMP}}$ and add penalties for abrupt changes
in actions and in joint, link, and pelvis motion.

\begin{table}[t]
\centering\small
\caption{Dribble task reward before applying motion guidance.}
\label{tab:app_dribble_reward}
\begin{tabular}{p{0.67\columnwidth}r}
\hline
Term & Weight\\\hline
Ball-velocity tracking weighted by $P$ & 0.70\\
Ball retention $P$ during forward motion & 0.15\\
Progress along the command direction & 0.10\\
Facing alignment during forward motion & 0.05\\\hline
\end{tabular}
\end{table}

Training varies the commanded ball direction and speed. For moving-ball
resets, we sample a reception point in front of the robot and place the
ball on a trajectory toward it. The reception curriculum widens the
range of incoming speeds and the reception area.

\subsection{Kick Training and Transition Coverage}
\label{app:skill_kick}
For each robot we use a reference motion that joins a locomotion approach to a right-foot kick. The splice is at frame 16 of the
50~Hz reference. Each reset samples uniformly from the union of Locomotion
and Dribble rollout caches. The cached root is aligned in yaw and planar
position to reference frame zero; cached joint positions and velocities are
retained, with joint-position jitter of magnitude 0.01~rad. The six motion
tracking rewards are disabled for the first ten policy steps (0.2~s), allowing
settling from the cached state.

For both robots we sample the contact point in a rectangle in the initial heading frame:
lateral displacement is in $[-0.5,0.5]$~m and forward displacement is between
0.15~m and the reference's forward span minus 0.25~m. A target is sampled
3--10~m from the contact point within $\pm60^\circ$ of reference heading.
The incoming ball has a sampled speed of 1--4~m/s and an approach-direction
offset in $[-80^\circ,80^\circ]$ relative to the reverse target direction.
Its initial position is solved backward from the contact time:
\begin{align}
 a&=0.03g,\quad \tau=\min(t_c,v_0/a),\\
 d&=v_0\tau-\tfrac12a\tau^2,\qquad
 \mathbf{p}_{b,0}=\mathbf{p}_{c}-d\widehat{\mathbf{v}}_0.
\end{align}

The sampled speed is capped when necessary to keep the initial ball within
2.5~m of the contact point. After initialization, the simulator computes ball motion from physical contacts.

\begin{table}[t]
\centering\small
\caption{Kick reward coefficients for the G1 and Q1 policies used in soccer.
A dash denotes an absent term. Coefficients precede timestep scaling.}
\label{tab:app_kick_reward}
\begin{tabular}{p{0.63\columnwidth}rr}
\hline
Term & G1 & Q1\\\hline
Reference torso position / orientation (each) & 0.3 & 0.3\\
Relative body position / orientation (each) & 1 & 1\\
Body linear / angular velocity (each) & 1 & 1\\
Ball-to-target distance & 1 & 4\\
Ball velocity toward target & 2 & 4\\
Robot-to-ball distance & 0.25 & ---\\
Kicking-foot proximity to ball & --- & 2\\
Correct-foot contact & 3 & 100\\
Ball direction after right-foot contact & --- & 4\\
Target-arrival bonus & --- & 200\\
Joint-velocity continuity & 0.5 & 0.5\\
Foot-velocity continuity & 0.5 & 0.5\\
Upright posture & 0.25 & 0.25\\
Squared action change & $-0.1$ & $-0.1$\\
Joint-limit violation / self-collision (each) & $-10$ & $-10$\\\hline
\end{tabular}
\end{table}

On both robots, the reward favors right-foot contact and ball velocity
toward the target (Table~\ref{tab:app_kick_reward}). Reaching the target
ends the episode successfully. The maximum episode duration is 4.5~s.

\subsection{Skill Policy Optimization}
\label{app:skill_optimization}
All three skills use feedforward actors with hidden layers of 512, 256,
and 128 units.
Table~\ref{tab:app_ppo} gives the PPO settings for Dribble and Kick.
Both skills use five epochs, four mini-batches, a clip parameter of 0.2,
discount 0.99, and \skillrevision{generalized advantage estimation~\cite{schulman2016gae} with $\lambda=0.95$}.

\begin{table}[t]
\centering\small
\caption{PPO settings for Dribble and Kick.}
\label{tab:app_ppo}
\begin{tabular}{lrrl}
\hline
Skill & Rollout steps & Learning rate & Schedule\\\hline
Dribble & 24 & $10^{-4}$ & Fixed\\
Kick & 48 & $10^{-3}$ & Adaptive\\\hline
\end{tabular}
\end{table}

\section{Humanoid MARL Design}
\label{app:marl}

\subsection{Observations, Communication, and Critic}
The maximum scene contains three red and three blue robots, plus a passive
ball. Each controlled robot receives a 53D high-level observation:
10 ego features, three previous-command features, and five neighbor slots
of eight features each (Table~\ref{tab:app_marl_obs}). Neighbor histories
retain identity across the two frames. Missing robots occupy masked slots;
their padding is excluded from encoding and attention. Empirical input
normalization is disabled because padded entries contain not-a-number values before masking.

\begin{table}[t]
\centering\small
\caption{Per-agent high-level observations. Planar position channels are
normalized by the current field half-length and half-width.}
\label{tab:app_marl_obs}
\begin{tabular}{p{0.62\columnwidth}r}
\hline
Component & Dimensions\\\hline
Own heading (sine, cosine) & 2\\
Ball position / velocity in ego frame & $2+2$\\
Attacking / defending goal in ego frame & $2+2$\\
Previous clipped high-level action & 3\\
Two teammate slots; two frames of relative position and heading & $2\times2\times4$\\
Three opponent slots; same history layout & $3\times2\times4$\\\hline
Total & 53\\\hline
\end{tabular}
\end{table}

During training, the actor selects each player's action from that player's
CMA token, computed from noisy observations. The centralized critic applies
the same encoder to the team's noise-free observations and combines the
resulting player tokens to estimate a single team value.
Position noise has uniform half-width 0.01 in
normalized field coordinates; velocity noise has half-width 0.05~m/s.
The GEE independently pools teammate and opponent information into
16D features per group. Concatenating these 32 features with the 13D ego and
previous-command block gives a 45D encoder input.

In CMA, the observation encoder uses two 128-unit layers with exponential linear unit (ELU) activations to produce each
observation token. The message MLP uses a single linear layer followed by ELU.
Active teammates are sorted by ball distance, followed by inactive slots.
The sequence is
$[B_0,M_0,B_1,M_1,\ldots]$, with learned priority and token-type embeddings.
A two-layer Transformer uses width 128, four attention heads, feed-forward
width 256, Gaussian error linear unit activation, zero dropout, a causal mask, and an inactive-token
padding mask. An observation token can attend to preceding observations and
messages, plus itself. The Gaussian actor MLP uses a 128-unit ELU hidden
layer to predict three action means from each player's 128D token. The
action standard deviations are learned parameters.

The critic head takes a 384D vector formed by concatenating the three
128D tokens in robot-slot
order, with zeros for inactive slots. Two 128-unit ELU hidden layers map
this vector to a scalar shared by all active teammates.
Each PPO mini-batch keeps teams intact for attention. Policy, value, and entropy
losses are averaged over active players. When active players have equal ball-distance scores, the stable sort preserves their input slot order.

\subsection{High-Level Actions and Skill Handoffs}
On both G1 and Q1, the high-level action is
$\mathbf{a}_i=(s_i,d_{x,i},d_{y,i})$. We discretize the continuous selector
$s_i$ to request one of three atomic skills: Locomotion for $s_i<-0.5$,
Dribble for $-0.5\leq s_i<0.5$, and Kick for $s_i\geq0.5$.
In Eq.~\eqref{eq:skill-policy}, $\hat{s}_i$ denotes the skill the robot executes.
\skillrevision{The selector and Kick command are clipped to $[-1,1]$.
Section~\ref{app:skill_commands} gives the speed limits for the
Locomotion and Dribble commands.}

On G1, the execution layer checks whether the ball is within 0.8~m and in the
front half-plane before using Dribble. A Dribble request outside this region
falls back to Locomotion. A walking request inside the region triggers
Dribble. The transition from Locomotion to Kick checks the predicted ball
position at the reference contact time. The controller also supports a
direct transition from Dribble to Kick. A rejected Kick request uses
Locomotion to approach the ball.

On Q1, Dribble can start when the ball is 0.28--0.36~m ahead, within
0.06~m laterally of the robot's heading axis, and moving at no more than
0.5~m/s. This entry region can also trigger Dribble automatically. Once
dribbling, the robot can continue while the ball remains within 0.45~m and
within $60^\circ$ of its heading. To switch from Locomotion to Kick, the
ball must be in front, within 2.5~m, and within the ball-motion model's
speed range of 0--4~m/s. Its predicted position at the reference
contact time must also lie in the Kick contact region described in
Sec.~\ref{app:skill_kick}. A direct handoff from Dribble to Kick bypasses
these ball-state checks.
Requests outside these conditions fall back to Locomotion.

\subsection{Team Rewards and Individual Kick Credit}
\label{app:humanoid_rewards}
Table~\ref{tab:app_marl_reward} gives the rewards for humanoid population training.
Team terms are shared by all active players on the learning team. Kick credit and
collision penalties are assigned to individual players. Each coefficient is
multiplied by the high-level timestep $\Delta t_H=0.2$~s. Thus a team goal
with coefficient 10 yields a reward of 2 per active player, before the
early-goal bonus and individual kick credit.

\begin{table*}[t]
\centering\small
\setlength{\tabcolsep}{3pt}
\caption{Humanoid soccer rewards during population training. Dense shaping rewards are disabled as the curriculum progresses.}
\label{tab:app_marl_reward}
\begin{tabular}{p{0.18\textwidth}p{0.55\textwidth}rp{0.12\textwidth}}
\hline
Term & Signal & Coefficient & Dense shaping\\\hline
Goal & $+1$ for scoring, $-1$ for conceding & 10 & No\\
Early goal & On scoring at time $t$ (s), $\max(1-t/45,0)$ & 4 & No\\
Kick leading to a goal & Kicker's credit, scaled by $\min(d_{\mathrm{kick}}/8,1)$ & 10 & No\\
Robot collision & Individual penalty for root separation below 0.2~m & $-10$ & No\\
Robot out & Number of learning-team players leaving the field & $-2$ & No\\
Ball out & Ball out after a learning-team touch & $-5$ & No\\
Fallen (G1) & Number of active learning-team players with root height below 0.55~m & $-0.4$ & No\\
Fallen (Q1) & Number of active learning-team players with root height below 0.30~m & $-5$ & No\\
Ball progress & Decrease in distance to the attacking goal, clipped to $[-2,2]$~m & 1 & Yes\\
Own approach & Maximum positive player velocity toward the ball, excluding players within 0.5~m & 0.1 & Yes\\
Opponent approach & Same approach signal for the opposing team & $-0.1$ & Yes\\
Opponent possession proxy & An active upright opponent within 0.45~m of the ball & $-0.5$ & Yes\\\hline
\end{tabular}
\end{table*}

A kick qualifies for individual credit if the kicker makes contact, the ball
exceeds 2~m/s, and the team scores within 5~s without an intervening opponent
touch. The distance $d_{\mathrm{kick}}$ is measured from the point of contact to
the goal in metres. Ball-progress shaping excludes ball displacement during
resets and throw-ins. Passing and tactical off-ball movement carry no explicit reward in either the attacking drills or the full games.

\section{Attacking Drills and Full Games}
\label{app:curriculum}
We start with attacking drills because learning to control the ball and coordinate an attack is difficult in a full humanoid game. Alongside $1\mathrm{v}1$ duels, we use $2\mathrm{v}1$ and $3\mathrm{v}2$ attacks so that teammates can practice using their numerical advantage. As the drills progress, the ball starts farther from the carrier. We then train in full games with one to three players per side, adjusting the field and starting positions according to match outcomes.

\subsection{Starting Positions for Attacking Drills}
\label{app:drill_initialization}
In the $2\mathrm{v}1$ and $3\mathrm{v}2$ drills, the ball carrier starts on one flank with support
across the pitch and defenders on the direct route to goal. The G1 MAPPO+FSP run
uses equal sampling weights for the three configurations.

\begin{table}[t]
\centering\small
\caption{Nominal starting positions for the $1\mathrm{v}1$, $2\mathrm{v}1$,
and $3\mathrm{v}2$ attacking drills on the 12~m$\times$12~m reference field.
Red attacks the negative $x$ direction. Slot centers scale with virtual field
half-extents; the sampling-square size stays fixed.}
\label{tab:app_drill_slots}
\begin{tabular}{lrrl}
\hline
Slot & $x$ (m) & $y$ (m) & Role\\\hline
Red 0 & 3.0 & 2.5 & Carrier\\
Red 1 & 1.5 & $-2.5$ & Opposite-flank support\\
Red 2 & 2.0 & 4.5 & Same-flank support\\
Blue 0 & 0.5 & 1.0 & First defender\\
Blue 1 & $-3.0$ & $-0.5$ & Deeper defender\\\hline
\end{tabular}
\end{table}

Each robot is sampled uniformly within a $3\times3$~m square around its
slot. Robot positions remain at least 0.5~m inside field boundaries. The sampler allows up to eight retries to seek 1~m between robots and 0.7~m
between the ball and each non-carrier. The carrier may start closer to the ball. The ball is kept
0.3~m inside the field and initially has zero velocity. Red robots face the
attacking goal; blue defenders face the carrier. In $1\mathrm{v}1$, kickoff
possession is balanced between teams with probability $1/2$. A separate
$1/2$ coin flip mirrors the whole formation laterally each episode, exposing
both attacking flanks.

\begin{table}[t]
\centering\small
\caption{Ball placement in the attacking drills. The curriculum promotion interval is 1,200 high-level control steps.
Offsets are relative to the carrier along and across its attack direction.}
\label{tab:app_drill_ball}
\begin{tabular}{crr}
\hline
Level & Forward interval (m) & Lateral half-width (m)\\\hline
0 & $[0.3,0.6]$ & 0.3\\
1 & $[0.6,1.2]$ & 0.5\\
2 & $[0.8,1.8]$ & 0.7\\
3 & $[1.0,2.5]$ & 1.0\\
4 & $[1.0,3.0]$ & 1.0\\\hline
\end{tabular}
\end{table}

\subsection{Team Sizes in Full Games}
In full games, each environment independently samples
$N_R,N_B\sim\mathrm{Uniform}\{1,2,3\}$ at construction. All nine compositions
have probability $1/9$, including numerical advantages and disadvantages.
The composition remains fixed for that environment across episode resets
within the run. The first $N_R$ and $N_B$ slots
are active; unused robots are parked outside the virtual field, masked from
observations, and excluded from active-player losses and relevant event
penalties.

\subsection{Field and Initial-Distance Progression}
\label{app:field_progression}
The virtual pitch increases in length while its width remains 12~m
(Table~\ref{tab:app_field}). Goal detection, spawning, positional
normalization, and boundary handling use each environment's virtual
dimensions. The rendered field markings can differ from the active boundary.

\begin{table}[t]
\centering\small
\caption{Field curriculum and episode limits for full games.}
\label{tab:app_field}
\begin{tabular}{crrr}
\hline
Level & Field (m) & Goal width (m) & Time limit (s)\\\hline
0 & $12\times12$ & 6.8 & 45\\
1 & $14\times12$ & 6.8 & 50\\
2 & $16\times12$ & 4.8 & 55\\
3 & $18\times12$ & 3.0 & 60\\\hline
\end{tabular}
\end{table}

The initial-distance curriculum for full games starts at level 0 near the
opponent goal. At level $d\in\{0,\ldots,4\}$, the interpolation fraction $d/4$
shifts the starting formation toward a normal full-pitch start. Population training allocates environments to the four field levels in a $4{:}2{:}1{:}1$ ratio. A win advances both levels by one and a loss moves them back by one, within their respective bounds. A draw leaves both levels unchanged.

Each environment uses dense shaping at initial-distance levels 0--3 and disables it at level 4. Dense shaping is subsequently disabled across all environments as training progresses.

\subsection{Episode Rules}
\label{app:episode_rules}
A goal ends the episode, and a scoreless timeout is a draw. A robot that
leaves the field incurs a team penalty and returns upright one metre inside
the boundary. When the ball goes out, the team that did not touch it last
takes a throw-in near the point of exit. The clock continues during both restarts.

\section{Simulation Physics and Training Randomization}
\label{app:physics}

\subsection{Nominal Contact Dynamics and PD Gains}
The ball is a passive sphere of radius 0.11~m and mass 0.43~kg. \skillrevision{In MuJoCo~\cite{todorov2012mujoco}, the}
sliding, torsional, and rolling friction parameters are $(0.62,0.001,0.03)$,
respectively, with six-dimensional contact enabled. The free-joint damping
is 0.0002, contact \texttt{solref} is $(0.004,0.35)$, and \texttt{solimp} is
$(0.95,0.99,0.001,0.5,2)$. Physics uses a 0.005~s timestep,
ten solver iterations, and twenty line-search iterations. The full soccer
scene allocates 12,000 constraints per environment.

\begin{table}[t]
\centering\small
\caption{Nominal joint PD gains for G1 and Q1 in humanoid soccer.
Left and right joints share gains. A dash denotes an absent joint.}
\label{tab:app_pd}
\setlength{\tabcolsep}{3pt}
\begin{tabular}{lrrrr}
\hline
 & \multicolumn{2}{c}{G1} & \multicolumn{2}{c}{Q1}\\
\cline{2-3}\cline{4-5}
Joint group & $K_p$ & $K_d$ & $K_p$ & $K_d$\\\hline
Hip pitch, hip yaw, waist yaw & 40.2 & 2.6 & 30 & 1.5\\
Hip roll, knee & 99.1 & 6.3 & 30 & 1.5\\
Ankle pitch and roll & 28.5 & 1.8 & 20 & 1.0\\
Waist roll & 28.5 & 1.8 & 30 & 1.5\\
Waist pitch & 28.5 & 1.8 & --- & ---\\
Shoulders, elbow & 14.3 & 0.9 & 30 & 1.5\\
Wrist roll & 14.3 & 0.9 & --- & ---\\
Wrist pitch and yaw & 16.8 & 1.1 & --- & ---\\\hline
\end{tabular}
\end{table}

On each robot, Locomotion, Dribble, and Kick send joint position targets to the
same PD controller, with the gains listed in Table~\ref{tab:app_pd}.
In simulation, the actuator accepts position targets without \texttt{ctrlrange}
clipping.

\subsection{Skill Training Randomization}
During reinforcement learning for Locomotion and Dribble, we independently
perturb observed linear velocity by $\pm0.5$~m/s, angular velocity by
$\pm0.2$~rad/s, projected gravity by $\pm0.05$, joint position by
$\pm0.01$~rad, and joint velocity by $\pm1.5$~rad/s. The critic receives a
ten-step history of observations without added noise. At startup, we sample
foot friction in $[0.3,1.2]$,
encoder bias in $[-0.015,0.015]$~rad, and torso center-of-mass offsets of
$\pm(0.025,0.025,0.03)$~m. Every 1--3~s, velocity pushes perturb planar
velocity by $\pm0.5$~m/s, vertical velocity by $\pm0.4$~m/s, roll/pitch rates
by $\pm0.52$~rad/s, and yaw rate by $\pm0.78$~rad/s.

For Kick, we randomize friction and encoder bias at startup and omit periodic
pushes. We also add observation noise with half-widths of 0.05~m for the
target, 0.03~m for ball position, and 0.1~m/s for ball velocity.

\section{Population Training Parameters}
\label{app:population_parameters}

\subsection{Opponent Sampling}
The main policy uses an SP fraction of $\eta=0.4$. When sampling historical
opponents, we use an additive floor of $f=0.01$ for wheeled robots and
$f=0.005$ for both humanoids.

\subsection{Payoff Evaluation}
In wheeled robot soccer with CMA, each policy pair plays $3\mathrm{v}3$
in 1,024 parallel environments.
On G1 and Q1, up to four pairs play concurrently across 512 environments.
Each pair plays in 128 environments covering all nine team-size combinations from
$1\mathrm{v}1$ to $3\mathrm{v}3$, with results pooled across sizes.
On all platforms, each policy plays red in
half of its environments and blue in the other half.

\begin{table}[!ht]
\centering\small
\renewcommand{\arraystretch}{1.12}
\caption{Wall-clock time for one head-to-head policy comparison and
for solving the full empirical game during FXP$^*$ training. Each timed policy pair plays for 300 high-level steps.}
\label{tab:app_payoff_cost}
\begin{tabular*}{\columnwidth}{@{}l@{\extracolsep{\fill}}rrr@{}}
\hline
 & Wheeled robot & G1 & Q1\\\hline
Parallel environments in total & 1,024 & 512 & 512\\
Environments per policy pair & 1,024 & 128 & 128\\
Amortized time per pair (s) & 14.4 & 86.8 & 54.3\\\hline
Final pool size $K$ & 8 & 24 & 14\\
Full-pool solve with floor (ms) & 0.61 & 0.78 & 0.64\\\hline
\end{tabular*}
\end{table}

We divide evaluation wall time by the number of new pairs. Timing for the wheeled robot
setting includes snapshot and pool-management overhead. For each final pool,
we report the median of 100 maximin solves with floor normalization on an
AMD Ryzen~9 8945HX CPU after ten warm-up calls.

\end{document}